%% file: main.tex
\documentclass[11pt]{article}

\usepackage[preprint]{acl}

\usepackage{times}
\usepackage{latexsym}
\usepackage[T1]{fontenc}
\usepackage[utf8]{inputenc}
\usepackage{microtype}
\usepackage{inconsolata}

\usepackage{booktabs}
\usepackage{amsfonts}
\usepackage{nicefrac}
\usepackage{xcolor}
\setcitestyle{citesep={,}}
\input{math_commands.tex}

\usepackage{graphicx}
\usepackage{subcaption}
\usepackage{caption}
\usepackage[capitalize,noabbrev]{cleveref}
\usepackage{multirow}
\usepackage{makecell}
\usepackage{tabularx}
\usepackage{longtable}
\usepackage{enumitem}
\usepackage{colortbl}
\usepackage{xspace}
\usepackage{amsmath}
\usepackage{amssymb}
\usepackage{mathtools}
\usepackage{amsthm}
\usepackage{bbm}
\usepackage{wrapfig}
\usepackage{float}
\usepackage{algorithm}
\usepackage{algpseudocode}
\usepackage{bm}
\usepackage{adjustbox}
\usepackage{soul}
\usepackage{tcolorbox}
\usepackage[normalem]{ulem}
\useunder{\uline}{\ul}{}
\usepackage{pifont}
\usepackage{tikz}
\usetikzlibrary{arrows.meta,positioning,calc}

\ifcsname DeclareUnicodeCharacter\endcsname
  \DeclareUnicodeCharacter{221E}{\ensuremath{\infty}}
\fi

\crefformat{table}{Table~#2#1#3}
\crefformat{figure}{Figure~#2#1#3}
\crefformat{section}{Section~#2#1#3}
\crefformat{appendix}{Appendix~#2#1#3}
\crefformat{equation}{Eq.~#2(#1)#3}

\definecolor{RowHighlight}{gray}{0.9}
\definecolor{SubHeaderRow}{gray}{0.94}
\definecolor{LexARow}{HTML}{D7F0DF}

\theoremstyle{plain}

\theoremstyle{definition}

\theoremstyle{remark}

\newcommand{\mname}{LexA\xspace}
\newcommand{\mfullname}{Lexical Adapters\xspace}

\title{\mname: Scaling Language Model Adaptation Beyond GPU Memory}

\author{
  Woomin Song$^{1, *}$\,
  JB Kim$^{1, *}$\,
  Daewon Choi$^{1}$\,
  Saket Dingliwal$^{2, \dagger}$\,
  \\
  \vspace{0.05in}
  \textbf{Jinwoo Shin}$^{1, \ddagger}$ \,
  \textbf{Aram Galstyan}$^{3, \ddagger}$
  \\
  $^{1}$KAIST \,
  $^{2}$Together AI \,
  $^{3}$Amazon AGI
  \\
  \url{https://woominsong.github.io/lexa/}
}

\usepackage[symbol]{footmisc}

\begin{document}
\hypersetup{hidelinks}

\maketitle

\footnotetext{$^{*}$ Equal contribution. $^{\dagger}$ Work done at Amazon. $^{\ddagger}$ Corresponding authors.
}

\input{section/abstract}
\input{section/introduction}
\input{section/related}
\input{section/method}
\input{section/experiments}
\input{section/analysis}
\input{section/conclusion}

\input{section/limitations}

\clearpage

\bibliography{references}

\clearpage
\appendix
\input{section/appendix}

\end{document}

%% file: math_commands.tex
\usepackage{amsmath,amsfonts,bm}

\def\eqref#1{equation~\ref{#1}}

\def\1{\bm{1}}

\DeclareMathAlphabet{\mathsfit}{\encodingdefault}{\sfdefault}{m}{sl}
\SetMathAlphabet{\mathsfit}{bold}{\encodingdefault}{\sfdefault}{bx}{n}

%% file: section/abstract.tex
\begin{abstract}
Parameter-efficient fine-tuning (PEFT) enables
adaptation of pretrained language models, but scaling
trainable capacity typically increases GPU memory costs.
We introduce \mname, a CPU-backed lexical adapter that
scales post-training capacity through a CPU-resident
embedding bank coupled with a compact GPU-resident module.
\mname selects informative lexical patterns from the
adaptation corpus and integrates their embeddings into
the frozen backbone through context-dependent gating.
Predictable lexical addressing enables early prefetching
and fine-grained CPU--GPU transfers, while sparse access
and deferred optimizer updates enable efficient training
with the embedding bank residing in CPU memory.
On a synthetic biography benchmark, expanding the lexical
bank from 4K to 128K entries improves QA accuracy from
26.65\% to 88.76\% while keeping GPU-resident adapter
parameters fixed at 10.10M, outperforming BoRA's 71.81\%
with 43.59M parameters.
\mname also improves knowledge acquisition on WikiDYK
(33.63\% vs.\ 25.64\% for LoRA) and achieves comparable
or better performance on downstream tasks.
Scaling the CPU-resident bank from 16K to 256K entries
maintains nearly constant training throughput with
modest GPU memory growth.
\end{abstract}

%% file: section/introduction.tex
\section{Introduction}
\label{sec:intro}

Parameter-efficient fine-tuning (PEFT) adapts pretrained
language models through small trainable modules while
keeping the backbone frozen~\citep{lora,bora,smora}.
Although effective for many downstream tasks, demanding
adaptations may require greater trainable capacity.
Increasing adapter size offers a straightforward way to
provide this capacity, but also increases GPU memory
and computation costs. This leads to our central research question:
\begin{center}
\emph{Can we leverage abundant CPU memory to scale
adaptation capacity with minimal GPU overhead?}
\end{center}

\input{figures/bio-residency-hero}

Sparse adapters reduce the computational cost of
larger parameter pools by activating only a subset
of parameters for each input~\citep{smora}.
This enables adaptation capacity to scale without a
proportional increase in per-token computation.
To extend capacity beyond GPU memory, however, we
must also consider how to efficiently access and
utilize a large CPU-resident parameter bank.

Advances in pre-training architectures have shown
the potential of lexical embeddings for expanding
model capacity.
For example, Engram~\citep{engram} and STEM~\citep{stem} demonstrate how these embeddings
complement neural computation through sparse
lookups.
Since their addresses can be determined directly from
input tokens, the required embeddings can be prefetched
before the layers that consume them.
Each lookup retrieves a compact vector rather than
a large transformation, making this access pattern suitable for CPU-backed adaptation.

Bringing lexical memory into post-training introduces
additional challenges.
Compared with large-scale pre-training, post-training
typically provides fewer observations for learning
individual lexical embeddings, making the selection
of useful patterns especially important.
Moreover, these embeddings must be integrated into
an existing frozen backbone to support downstream
adaptation.
Addressing these challenges requires careful allocation
of lexical capacity and context-aware integration
with pretrained representations.

To address these challenges, we introduce
\textbf{\mfullname{} (\mname)}, a CPU-backed adaptation
architecture that combines a large bank of learnable
lexical embeddings in CPU memory with a compact
GPU-resident gated adaptation module.
The lexical bank provides additional trainable capacity
without enlarging the shared GPU-resident module.
Through context-dependent gating, the module integrates
retrieved lexical embeddings into the frozen backbone
to support downstream adaptation.

To realize this design, \mname selects informative lexical
patterns using adaptation-corpus statistics and assigns
them dedicated embeddings.
Matching unigrams, bigrams, and trigrams provides
predictable addresses for early CPU-memory prefetching,
while retrieving only compact embedding vectors.
Combining matches across multiple $n$-gram orders allows
more embeddings to receive training signals.
Crucially, \mname keeps the lexical bank in CPU memory
throughout training, transferring only the required
embeddings to the GPU for computation.
Sparse access and deferred optimizer updates avoid
processing the entire bank at every training step,
enabling efficient training with a large CPU-resident
parameter bank.

Our experiments demonstrate substantial gains in
knowledge acquisition from scaling CPU-resident capacity.
As shown in \Cref{fig:bio-residency}, increasing the
lexical bank from 4K to 128K entries improves biography
QA accuracy from 26.65\% to 88.76\%, while keeping
GPU-resident adapter parameters fixed at 10.10M.
The strongest evaluated baseline, LoRA with $r=128$,
reaches 72.28\% accuracy with 80.74M GPU-resident adapter parameters.

The benefits extend to real-world knowledge acquisition
on WikiDYK~\citep{wikidyk}, where \mname achieves
33.63\% accuracy compared with 25.64\% for LoRA.
Importantly, scaling the CPU-resident lexical bank from
16K to 256K entries maintains nearly constant training
throughput at approximately 25.6K supervised tokens/s,
with only modest growth in GPU memory usage.
At 256K entries, CPU-backed training also reduces
peak GPU memory from 72.0 to 63.8 GiB compared with
keeping the bank on the GPU, while maintaining
comparable throughput.

Our analyses show that lexical pattern selection
from the adaptation corpus affects
knowledge acquisition performance.
We also find that model predictions depend more
strongly on lexical embeddings in later Transformer
layers, revealing uneven contributions of lexical
memory across the backbone.
Finally, interventions on lexical routing can redirect
entity-specific factual predictions without modifying
input tokens or model weights.

%% file: figures/bio-residency-hero.tex
\begin{figure}[t]
\centering
\includegraphics[width=\columnwidth]{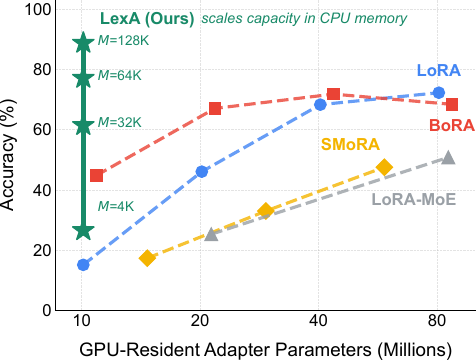}
\caption{\textbf{Scaling capacity with CPU memory.}
We compare accuracy on a synthetic biography
benchmark based on \citet{bio1}, using Qwen3-0.6B-Base.
As the baselines scale their GPU-resident
parameters, \mname expands its CPU-resident
lexical bank from 4K to 128K entries with
its GPU-resident module fixed at 10.10M parameters.
}
\label{fig:bio-residency}
\end{figure}

%% file: section/related.tex
\section{Related Work}
\label{sec:related}

\paragraph{Lexical memory and conditional adaptation.}
Recent work explores lexical embeddings as a way to expand
model capacity through sparse, predictable lookups.
During pre-training, Engram~\citep{engram} uses hashed $n$-gram embeddings, while
STEM~\citep{stem} and Gemma 3n~\citep{crgemma}
use context-dependent gates to modulate token-indexed
per-layer embeddings.
Engram Adapter~\citep{embeddingadapter} extends conditional
lexical memory to frozen models for domain specialization.
In contrast, \mname focuses on scaling post-training
adaptation capacity through a large CPU-resident
lexical bank and a compact GPU-resident module.

\paragraph{Parameter-efficient and sparse adaptation.}
Parameter-efficient fine-tuning (PEFT) enables efficient
model adaptation by reducing trainable parameters and
GPU memory requirements.
LoRA parameterizes updates in low-rank form~\citep{lora},
while BoRA improves expressivity through block-specific
coefficients~\citep{bora}.
Sparse adapters such as SMoRA~\citep{smora} and
LoRA mixtures selectively activate ranks or experts
to expand parameter capacity.

CPU offloading can further reduce GPU memory usage~\citep{meft}, but introduces
additional data transfer and computation overhead.
Efficient CPU-backed adaptation therefore depends
not only on sparse activation, but also on how
parameters are accessed.
\mname addresses this challenge through predictable
token-derived addressing and fine-grained lexical
embedding lookups.

%% file: section/method.tex
\section{LexA}
\label{sec:method}
In this section, we present \mname, a CPU-backed adaptation architecture that pairs a large bank of learnable lexical embeddings in CPU memory with a compact GPU-resident gate module. We first outline the design principles (\S\ref{sec:method-principles}), then describe the gated embedding architecture (\S\ref{sec:method-architecture}), corpus-aware lexical routing (\S\ref{sec:method-bank}), and efficient CPU-resident training (\S\ref{sec:method-impl}).

\subsection{Design Principles}
\label{sec:method-principles}

Our goal is to leverage large CPU memory as additional adaptation capacity with minimal GPU memory and computation overhead. To this end, we identify three key design principles that guide the architecture and implementation of \mname.

\paragraph{Predictable addressing.}
The addresses of required CPU-resident parameters should be known sufficiently early to allow prefetching before they are needed. If parameter selection depends on intermediate hidden states, the available time for prefetching may be limited. We therefore aim for an addressing mechanism that identifies required parameters well ahead of their use.

\paragraph{Fine-grained access.}
Accessing CPU-resident parameters should incur minimal CPU-GPU communication overhead. The amount of data transferred per access should remain small, even as the total parameter bank grows. We therefore prefer fine-grained parameter access over transferring large parameter blocks for each computation.

\paragraph{Efficient training at scale.}
Training cost should remain manageable as the CPU-resident parameter bank grows. Updating the entire bank at every training step would make optimization increasingly expensive. Instead, computation and optimizer updates should scale with the parameters accessed at each step, rather than the total bank size.

\subsection{Gated Lexical Embeddings}
\label{sec:method-architecture}
\input{figures/main_figure}

To leverage a large CPU-resident parameter bank for adaptation, we need a way to integrate its retrieved information into a frozen backbone. We achieve this by associating learnable embeddings with lexical patterns  and incorporating the retrieved embeddings through a compact GPU-resident gated adaptation module.

\paragraph{Lexical and Shared Embeddings.}
\mname maintains a CPU-resident lexical bank
$\mathbf{E}\in\mathbb{R}^{M\times r}$,
where $M$ is the number of selected lexical patterns
and $r$ is the embedding dimension.
Each row stores a learnable lexical embedding
$\mathbf{v}_j=\mathbf{E}_{j,:}^{\top}\in\mathbb{R}^{r}$
associated with a selected lexical pattern (i.e., a token $n$-gram).
At token position $t$, matching lexical embeddings
are combined into an aggregated lexical embedding
$\mathbf{e}_t\in\mathbb{R}^{r}$.
Since the bank contains only selected patterns,
some positions have no matching entries.
To complement these sparse lexical embeddings,
we introduce a learnable shared embedding
$\mathbf{s}\in\mathbb{R}^{r}$
that contributes at every position,
including those without lexical matches.
The combined embedding $\mathbf{s}+\mathbf{e}_t$
captures both general adaptation and pattern-specific information.

\paragraph{Context-dependent gating.}
A compact GPU-resident module integrates the combined embedding into the frozen model.
To enable context-aware modulation, we introduce a trainable
gate projection $\mathbf{G}\in\mathbb{R}^{r\times d_{\mathrm{in}}}$
and output projection $\mathbf{P}\in\mathbb{R}^{d_{\mathrm{out}}\times r}$
alongside each frozen weight matrix
$\mathbf{W}\in\mathbb{R}^{d_{\mathrm{out}}\times d_{\mathrm{in}}}$,
where $d_{\mathrm{in}}$ and $d_{\mathrm{out}}$ denote its input
and output dimensions.
Given a hidden state $\mathbf{x}_t\in\mathbb{R}^{d_{\mathrm{in}}}$,
the adapted output is
\begin{equation}
    \mathbf{y}_t = \mathbf{W}\mathbf{x}_t
    + \mathbf{P}\left[
        \operatorname{SiLU}(\mathbf{G}\mathbf{x}_t)
        \odot (\mathbf{s}+\mathbf{e}_t)
    \right].
    \label{eq:rama}
\end{equation}
Here, $\odot$ denotes element-wise multiplication.
The gate projection modulates the combined embedding
based on the current hidden state, while $\mathbf{P}$ maps the
resulting $r$-dimensional representation into the output space.
When no lexical pattern matches, $\mathbf{e}_t=\mathbf{0}$,
and the shared embedding provides a common adaptation path.

\paragraph{Capacity and placement.}
Each lexical embedding adds $r$ trainable parameters per
projection site, independent of the input and output dimensions.
Increasing the CPU bank size expands adaptation capacity while
the GPU-resident gate projection $\mathbf{G}$,
output projection $\mathbf{P}$, and shared embedding $\mathbf{s}$
remain fixed in size. Each projection site maintains its own lexical bank, gate projection, output projection, and shared embedding,
while the selected lexical patterns are shared across sites.
For simplicity, we omit the projection-site index.

\subsection{Corpus-Aware Lexical Routing}
\label{sec:method-bank}

To use the lexical bank, we must determine
which patterns receive dedicated embeddings and how they
are retrieved during adaptation.
We address these challenges through corpus-aware pattern
selection and exact multi-order lookup, enabling predictable
access to compact lexical embeddings.

\paragraph{Corpus-aware pattern selection.}
Unlike large-scale pre-training, post-training provides relatively limited opportunities to learn individual lexical embeddings. We therefore prioritize patterns that occur frequently enough to be learned while remaining informative about specific training records. To balance these properties, we rank candidate lexical patterns using a TF-IDF-inspired scoring function. For each candidate pattern $u$ (a token unigram, bigram, or trigram), we compute
\begin{equation}
    \operatorname{score}(u)
    = \log \left( 1+c(u)\right)
      \log\frac{N}{\operatorname{df}(u)},
    \label{eq:bank-score}
\end{equation}
where $c(u)$ is the total number of occurrences of $u$,
$\operatorname{df}(u)$ is the number of training records
containing $u$, and $N$ is the total number of training
records.
We select the top $M$ eligible patterns as lexical keys,
each associated with a dedicated embedding in the bank.
Pattern selection uses only the training corpus and respects
record and excluded-token boundaries.
Further details on normalization and tie-breaking
are provided in \Cref{app:bank-details}.

\paragraph{Exact multi-order lookup.}
At each token position $t$, we consider the unigram, bigram,
and trigram ending at that position and check whether each
matches a selected lexical key in the bank.
Let $\mathcal{R}_t$ denote the set of bank row indices
corresponding to these matches.
We retrieve their embeddings and sum them to obtain
the aggregated lexical embedding:
\begin{equation}
    \mathbf{e}_t
    = \sum_{j\in\mathcal{R}_t}\mathbf{v}_j,
    \qquad |\mathcal{R}_t|\leq 3.
    \label{eq:lexical-aggregation}
\end{equation}
We combine embeddings from all matching $n$-gram orders
rather than selecting only the longest match, allowing more
lexical embeddings to receive training signals at each position.
If no lexical key matches, $\mathcal{R}_t$ is empty
and $\mathbf{e}_t=\mathbf{0}$.
We use the same lowercase and whitespace normalization
for pattern selection and lookup, without modifying
the backbone inputs or training targets.

Our routing mechanism satisfies the first two design principles
introduced in \S\ref{sec:method-principles}.
First, it enables \emph{predictable addressing}: since lexical matching depends only on input tokens, the required
row indices can be determined before the corresponding
model projections execute, providing time for CPU-memory
prefetching.
Second, it enables \emph{fine-grained access}: each projection
site retrieves at most three $r$-dimensional embeddings
per token, regardless of the total bank size $M$.
Across $T$ token positions in a batch,
at most $\min(M,3T)$ distinct bank rows are accessed per projection site.

\subsection{Efficient CPU-Resident Training}
\label{sec:method-impl}

To efficiently train a large lexical bank stored in CPU memory,
\mname processes only the bank rows accessed at each training
step, avoiding full-bank operations as capacity grows.

\paragraph{Sparse CPU-bank access.}
We maintain the lexical bank and its optimizer states
in CPU memory, while the gate projection, output projection,
and shared embedding reside on the GPU.
At each training step, token-derived routing identifies
the required bank rows in advance, allowing their
embeddings to be fetched for GPU computation.
Only the accessed embeddings need to be transferred,
rather than the entire bank.

\paragraph{Sparse optimizer updates.}
We use deferred AdamW updates to avoid updating the
entire lexical bank at every training step.
Updates to inactive rows are applied when they are
accessed again, preserving the dense AdamW recurrence
in exact arithmetic. We replay each missed step with zero
gradient, including the parameter updates due to momentum
and weight decay.

%% file: figures/main_figure.tex
\begin{figure}[t]
\centering
\includegraphics[width=\columnwidth]{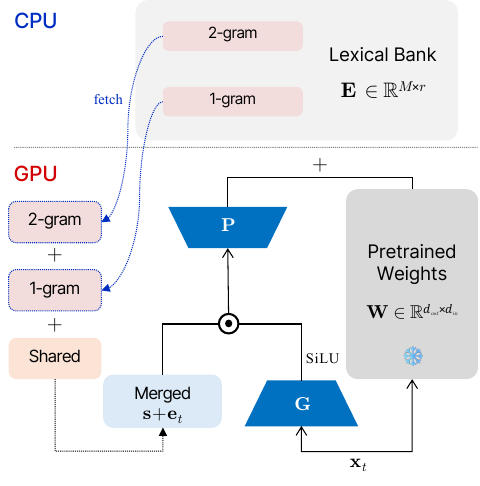}
\caption{\textbf{Overview of \mname.} At each projection site, token-derived addresses retrieve lexical vectors from a CPU-resident bank. A shared vector $\mathbf{s}$ and the retrieved vectors are modulated by the context-dependent gate $\mathbf{G}$ and mapped through the output projection $\mathbf{P}$. Blue denotes shared trainable computation, orange denotes lexical memory access, and $\mathbf{W}$ is frozen.}
\label{fig:overview}
\end{figure}

%% file: section/experiments.tex
\section{Experiments}
\label{sec:exp}
\label{sec:results-a}
In this section, we evaluate whether \mname can improve adaptation quality
by leveraging additional CPU memory while keeping GPU
memory and training costs low.
We first study capacity scaling on synthetic biographies
(\S\ref{sec:results-c}), followed by natural-language
knowledge acquisition (\S\ref{sec:results-d}) and
general-purpose adaptation (\S\ref{sec:results-e}).
Finally, we evaluate training and inference efficiency as the lexical
bank grows (\S\ref{sec:results-f}).

\paragraph{Common setup and baselines.}
We compare \mname against two categories of PEFT methods.
For dense adapters, we include LoRA~\citep{lora}
as the standard baseline and BoRA~\citep{bora}
as a recent, more expressive variant.
For sparsely activated adapters, we evaluate
SMoRA~\citep{smora} and a straightforward LoRA-MoE
following the expert-routing setup in SMoRA.
All methods use the same backbone, training data,
target projections, and training exposure within each
setting.
We select adapter configurations to approximately match
the number of parameters activated per token, rather than
nominal rank.

We report two measures of adapter size.
\emph{Active Params} counts the maximum number of adapter
parameters accessed per token, including routers.
\emph{GPU Params} counts adapter parameters
in GPU memory, excluding the CPU-resident lexical bank.

\input{tables/practical}
\subsection{Scaling}
\label{sec:results-c}

We investigate how \mname scales with lexical bank capacity
and the amount of knowledge to be acquired.
We use synthetic biographies based on the bioS dataset
of \citet{bio1}, generated with code from \citet{bio2}.
Our experiments cover populations of 8K, 16K, and
32K individuals, with the largest setting referred
to as Bio32K.
During training, the model learns from biographies of all
individuals, but receives question-answer pairs for only
half of them.
We evaluate factual acquisition using QA accuracy on the remaining individuals.
This measures whether the model can answer questions about
facts in biographies without direct training on the questions.

\paragraph{Scaling with CPU memory.}
\Cref{fig:bio-residency} illustrates how \mname scales
adaptation capacity through CPU memory while keeping
GPU-resident parameters fixed.
As the lexical bank grows from 4K to 128K entries,
accuracy increases by 62.11\,pp, from 26.65\% to 88.76\%,
while the GPU-resident module remains fixed at 10.10M
parameters.
In contrast, the evaluated baselines scale capacity
by increasing their GPU-resident adapter parameters.
The strongest evaluated baseline, LoRA with $r=128$,
reaches 72.28\% accuracy with 80.74M GPU-resident adapter parameters.
These results demonstrate that \mname can achieve
stronger factual acquisition by scaling CPU-resident
lexical capacity without enlarging its GPU-side module.

\input{figures/bio_scaling}

\paragraph{Knowledge scaling.}
We further investigate how \mname performs as the
number of biography profiles increases.
We scale the lexical bank alongside the population,
using 32K, 64K, and 128K entries for 8K, 16K, and
32K individuals, respectively.
As shown in \Cref{fig:bio-scaling}, \mname achieves
81.45\%, 86.13\%, and 88.76\% accuracy,
outperforming all four baselines at each population size.
All methods are evaluated after 5,210 training updates,
with fixed adapter configurations for the baselines.
These results show that \mname can effectively scale
its CPU-resident capacity to accommodate larger
knowledge inventories.
\Cref{tab:million} shows that further increasing the bank
to 1M entries improves accuracy on Bio100K but lowers it on Bio32K.

\subsection{Knowledge Acquisition}
\label{sec:results-d}

We next evaluate whether \mname's advantages extend from synthetic biographies to real-world factual knowledge acquisition.
We use WikiDYK~\citep{wikidyk}, a benchmark built from
real-world facts in Wikipedia.
It evaluates factual recall (reliability), inference
from learned facts (generality), robustness to question
rewording (paraphrase), and multi-hop reasoning
that connects new and existing knowledge (portability).

Inspired by prior knowledge acquisition work~\citep{smt}, we augment
WikiDYK's training data with factual rewrites and
short explanations preceding the original answers.
We report acquisition accuracy as the average
final-answer substring accuracy across the four
evaluation categories.

\input{tables/tasks}
\input{tables/memory}

As shown in \Cref{tab:practical}, \mname achieves
33.63\% acquisition accuracy, outperforming LoRA
(25.64\%) by 7.99\,pp and surpassing all other evaluated baselines.
The advantage persists at the higher active
parameter budget, where \mname reaches 36.19\%.
The improvements across reliability, generality,
and paraphrase indicate that \mname can acquire
natural-language factual knowledge and answer
different formulations of related questions.

\subsection{Beyond Knowledge Acquisition}
\label{sec:results-e}

\input{section/tasks}

\input{section/memory}
\input{tables/training-scaling}
\subsection{Efficiency}
\label{sec:results-f}

We evaluate whether \mname can efficiently train with
increasingly large CPU-resident lexical banks.
We measure training throughput and GPU memory usage as
the bank grows, and compare CPU-resident and GPU-resident
banks to evaluate the cost of accessing CPU memory.

As shown in \Cref{tab:training-scaling}, increasing the
lexical bank from 16K to 256K entries expands the total
trainable parameters from 69.9M to 840.6M.
Despite this increase, training throughput remains nearly
constant at approximately 25.6K supervised tokens/s,
while peak GPU memory grows modestly from 61.2 to
63.8\,GiB.

At 256K entries, CPU-bank training achieves similar
throughput to GPU-bank training (25.628K versus
25.810K supervised tokens/s), while reducing peak GPU
memory from 72.0 to 63.8\,GiB.
These results demonstrate that \mname can leverage
substantially larger CPU-resident banks
with efficient training and modest GPU memory usage.

\paragraph{Inference efficiency.}
CPU placement saves GPU memory with a modest slowdown.
At 256K entries and batch size 32, peak usage falls from
15.15 to 12.44\,GiB while generation throughput drops 2.8\%.
Decoding throughput drops 4.7\% at batch size one.
See Appendix~\ref{app:inference-efficiency} for details and latency analysis.

%% file: tables/practical.tex
\begin{table*}[!t]
\centering\footnotesize
\setlength{\tabcolsep}{1.1pt}
\begin{tabular}{lccccccc}
\toprule
Method & \makecell{Active\\Params (M) $\downarrow$} & \makecell{GPU\\Params (M) $\downarrow$} & Reliability $\uparrow$ & Generality $\uparrow$ & Paraphrase $\uparrow$ & Portability $\uparrow$ & Average $\uparrow$ \\
\midrule
\rowcolor{SubHeaderRow}
\multicolumn{8}{c}{\textit{Lower active budget ($\sim$18--21M)}} \\
\midrule
LoRA ($r{=}16$) & 18.46 & 18.46 & 30.65 & 39.61 & 25.92 & \phantom{0}6.39 & 25.64 \scalebox{0.6}{$\pm 0.47$} \\
BoRA ($r{=}16,\,b{=}16$) & 19.27 & 19.27 & 32.66 & 40.76 & 28.09 & \phantom{0}5.80 & 26.83 \scalebox{0.6}{$\pm 0.48$} \\
SMoRA ($R{=}16,\,k{=}9$) & 18.53 & 26.61 & 29.43 & 38.44 & 25.37 & \phantom{0}6.49 & 24.93 \scalebox{0.6}{$\pm 0.47$} \\
LoRA-MoE ($E{=}4,\,r{=}8,\,k{=}2$) & 20.50 & 38.97 & 33.32 & 40.83 & 28.19 & \phantom{0}7.09 & 27.36 \scalebox{0.6}{$\pm 0.47$} \\
\rowcolor{LexARow}
\textbf{\mname} ($r{=}16,\,M{=}256\mathrm{K}$) & 18.48 & 18.47 & \textbf{42.81} & \textbf{49.02} & \textbf{34.91} & \textbf{\phantom{0}7.80} & \textbf{33.63} \scalebox{0.6}{$\pm 0.51$} \\
\midrule
\rowcolor{SubHeaderRow}
\multicolumn{8}{c}{\textit{Higher active budget ($\sim$37--39M)}} \\
\midrule
LoRA ($r{=}32$) & 36.93 & 36.93 & 38.04 & 43.88 & 33.28 & \phantom{0}7.38 & 30.64 \scalebox{0.6}{$\pm 0.49$} \\
BoRA ($r{=}32,\,b{=}16$) & 38.54 & 38.54 & 39.29 & 45.00 & 33.60 & \phantom{0}8.99 & 31.72 \scalebox{0.6}{$\pm 0.51$} \\
SMoRA ($R{=}32,\,k{=}18$) & 37.06 & 53.22 & 37.26 & 42.62 & 31.77 & \phantom{0}8.62 & 30.07 \scalebox{0.6}{$\pm 0.49$} \\
LoRA-MoE ($E{=}4,\,r{=}16,\,k{=}2$) & 38.97 & 75.89 & 39.47 & 44.53 & 34.60 & \phantom{0}9.61 & 32.05 \scalebox{0.6}{$\pm 0.51$} \\
\rowcolor{LexARow}
\textbf{\mname} ($r{=}32,\,M{=}256\mathrm{K}$) & 36.95 & 36.94 & \textbf{46.19} & \textbf{49.75} & \textbf{38.81} & \textbf{10.01} & \textbf{36.19} \scalebox{0.6}{$\pm 0.52$} \\
\bottomrule
\end{tabular}
\caption{\textbf{Knowledge acquisition on WikiDYK.} We report extracted-answer substring accuracy (\%) using the Qwen2.5-1.5B-Base backbone. Average is the equally weighted mean of the four splits, with a normal-approximation 95\% CI computed from fact-cluster bootstrap standard errors. The two groups approximately match active adapter budgets. Best values within each budget group are shown in \textbf{bold}.}
\label{tab:practical}
\end{table*}

%% file: figures/bio_scaling.tex
\begin{figure}[t]
\centering
\includegraphics[width=\columnwidth]{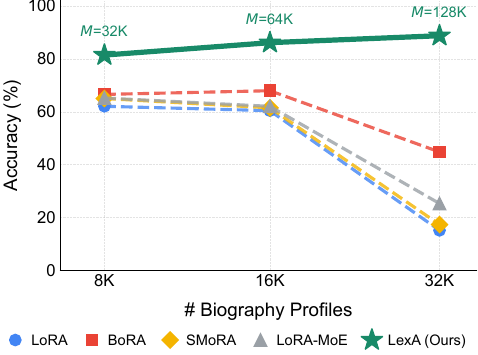}
\caption{
\textbf{Knowledge acquisition across biography population sizes.}
Accuracy on synthetic biographies using
Qwen3-0.6B-Base.
LexA scales its lexical bank from 32K to 64K and 128K
entries, respectively, while maintaining a fixed
GPU-resident module.
All baselines use fixed adapter configurations across
population sizes, with matched active
parameters.
}
\label{fig:bio-scaling}
\end{figure}

%% file: tables/tasks.tex
\begin{table*}[!t]
\centering\footnotesize
\setlength{\tabcolsep}{3pt}
\begin{adjustbox}{max width=\textwidth}
\begin{tabular}{lcccccccccc}
\toprule
Method & \makecell{Active\\Params (M) $\downarrow$} & \makecell{GPU\\Params (M) $\downarrow$} & Few-NERD & TriviaQA & MNLI & Mt$\to$En & Ga$\to$En & HumanEval+ & MBPP+ & Avg. \\
\midrule
LoRA & 17.43 & 17.43 & 67.8 & 34.3 & 88.8 & 64.7 & 46.9 & 37.2 & 59.3 & 57.0 \\
BoRA & 18.24 & 18.24 & 68.2 & 33.5 & 89.5 & 65.0 & 46.9 & 37.8 & 58.2 & 57.0 \\
SMoRA & 18.06 & 25.69 & 68.6 & 34.0 & 88.5 & 65.3 & 46.8 & 39.6 & 56.9 & 57.1 \\
LoRA-MoE & 19.50 & 36.93 & 68.2 & 33.8 & 89.5 & 64.9 & 46.6 & 42.1 & 57.1 & 57.5 \\
\rowcolor{LexARow}
\mname & 17.45 & 17.44 & 69.5 & 35.3 & 90.1 & 65.3 & 47.1 & 41.5 & 58.5 & 58.2 \\
\bottomrule
\end{tabular}
\end{adjustbox}
\caption{\textbf{General-purpose adaptation on seven benchmarks.}
We report scores using Qwen3-1.7B-Base.
We use entity-level micro-F1 for Few-NERD, exact match for TriviaQA,
accuracy for MNLI, chrF++ for Maltese and Irish to English, and pass@1 for code generation.
Avg.\ is the equally weighted mean of the seven scores.}
\label{tab:tasks}
\end{table*}

%% file: tables/memory.tex
\begin{table*}[!t]
\centering\footnotesize
\setlength{\tabcolsep}{5pt}
\begin{adjustbox}{max width=\textwidth}
\begin{tabular}{lcccccccccc}
\toprule
& \multicolumn{2}{c}{Memory access} & \multicolumn{2}{c}{Params} & \multicolumn{3}{c}{Performance $\uparrow$} & \multicolumn{3}{c}{Training efficiency} \\
\cmidrule(lr){2-3}\cmidrule(lr){4-5}\cmidrule(lr){6-8}\cmidrule(lr){9-11}
Method & Bank & Address & Active & Total & Bio32K & WikiDYK & General
& \makecell{Transfer\\(KB/tok) $\downarrow$}
& \makecell{Throughput\\(tok/s) $\uparrow$}
& \makecell{GPU Peak\\(GiB) $\downarrow$} \\
\midrule
Engram Adapter & GPU & Token & $1.01\times$ & $1.00\times$ & \phantom{0}5.0 & 18.9 & 51.7 & \phantom{00}0.0 & 4,927 & 22.0 \\
MEFT & CPU & Hidden state & $1.01\times$ & $1.00\times$ & 41.6 & 28.6 & 53.1 & 927.5 & \phantom{0,}767 & 15.0 \\
\rowcolor{LexARow}
\mname & CPU & Token & $1.00\times$ & $1.00\times$ & 88.8 & 33.6 & 58.2 & \phantom{0}24.8 & 3,726 & 12.6 \\
\bottomrule
\end{tabular}
\end{adjustbox}
\caption{\textbf{Comparison with memory-based adapters.}
Active and total parameter ratios are relative to \mname on Bio32K.
WikiDYK uses the lower active budget.
General denotes the average over the seven benchmarks in \Cref{tab:tasks}.
We measure bidirectional transfer per input token, training throughput, and peak GPU memory
on Qwen2.5-1.5B using an RTX 3090.}
\label{tab:memory}
\end{table*}

%% file: section/tasks.tex
We further evaluate whether \mname can support general-purpose
adaptation beyond factual knowledge acquisition.
We fine-tune Qwen3-1.7B-Base separately for named entity
recognition, open-domain QA, natural language inference,
machine translation, and code generation.
We use the same checkpoint for HumanEval+ and MBPP+.

As shown in \Cref{tab:tasks}, \mname achieves an average
score of 58.2, compared with 57.0 to 57.5 across
the evaluated baselines, consistently achieving comparable or better performance on all tasks.

%% file: section/memory.tex
\subsection{Comparison with Memory Adapters}
\label{sec:memory}

To assess the benefits of using CPU memory to scale
adaptation capacity, we compare \mname with Engram Adapter~\citep{embeddingadapter}
and MEFT~\citep{meft}.
Engram Adapter keeps its lexical embeddings on the GPU,
while MEFT stores adapter weights on the CPU and uses
intermediate hidden states to select experts.
At comparable active and total parameter budgets,
\mname substantially outperforms them on Bio32K,
WikiDYK, and general-purpose adaptation (\Cref{tab:memory}).

Token-derived addresses enable \mname to prefetch
lexical embeddings from the CPU.
With its CPU-resident bank, \mname uses 42.7\% less
peak GPU memory than Engram Adapter.
By retrieving compact embeddings, \mname transfers
$1/37$ as many bytes per token and achieves $4.9\times$
the training throughput of MEFT.

%% file: tables/training-scaling.tex
\begin{table}[!t]
\centering\footnotesize\setlength{\tabcolsep}{2.2pt}
\scalebox{0.86}{\begin{tabular}{lccccc}
\toprule
Method & \makecell{Bank\\$M$} & \makecell{GPU Params\\(M) $\downarrow$} & \makecell{Total Params\\(M) $\downarrow$} & \makecell{Training\\Ktok/s $\uparrow$} & \makecell{GPU Peak\\GiB $\downarrow$} \\
\midrule
\rowcolor{SubHeaderRow}
\multicolumn{6}{c}{\textit{Baselines}} \\
\midrule
LoRA & -- & \phantom{0}18.5 & \phantom{0}18.5 & 26.660 & 59.5 \\
BoRA & -- & \phantom{0}19.3 & \phantom{0}19.3 & 22.313 & 62.4 \\
SMoRA & -- & \phantom{0}26.6 & \phantom{0}26.6 & 21.076 & 75.9 \\
LoRA-MoE & -- & \phantom{0}39.0 & \phantom{0}39.0 & 20.890 & 75.8 \\
\midrule
\rowcolor{SubHeaderRow}
\multicolumn{6}{c}{\textit{\mname w/ CPU bank}} \\
\midrule
\mname & 16K & \phantom{0}18.5 & \phantom{0}69.9 & 25.625 & 61.2 \\
\mname & 32K & \phantom{0}18.5 & 121.2 & 25.762 & 61.5 \\
\mname & 64K & \phantom{0}18.5 & 224.0 & 25.622 & 62.0 \\
\mname & 128K & \phantom{0}18.5 & 429.5 & 25.603 & 63.0 \\
\mname & 256K & \phantom{0}18.5 & 840.6 & 25.628 & 63.8 \\
\midrule
\rowcolor{SubHeaderRow}
\multicolumn{6}{c}{\textit{\mname w/ GPU bank}} \\
\midrule
\mname & 256K & 840.6 & 840.6 & 25.810 & 72.0 \\
\bottomrule
\end{tabular}
}
\caption{\textbf{Training efficiency across lexical bank sizes.} We measure training throughput, peak GPU memory allocation, and GPU-resident and total trainable parameters on Qwen2.5-1.5B-Base using an H100 80GB. All configurations use a maximum sequence length of 2K, microbatch size 8, and global batch size 32, without activation checkpointing. Throughput counts supervised tokens per second. GPU Params counts permanently GPU-resident trainable weights. Total Params includes the full lexical bank.}
\label{tab:training-scaling}
\end{table}

%% file: section/analysis.tex
\section{Analysis}
\label{sec:analysis}
In this section, we analyze how \mname learns and utilizes lexical embeddings
for factual knowledge acquisition.
We first examine the impact of lexical pattern selection
and architectural components (\S\ref{sec:analysis-a}),
then investigate where lexical embeddings contribute
within the frozen backbone (\S\ref{sec:analysis-placement}).
We also examine the robustness of \mname to lexical variations
(\S\ref{sec:variation}) and study whether learned lexical embeddings
can directly influence factual outputs through
controlled interventions (\S\ref{sec:analysis-steering}).

\subsection{Lexical Memory Design and Analysis}
\label{sec:analysis-a}
\input{tables/selection-current}

\paragraph{Lexical pattern selection.}
In post-training, lexical embeddings must be learned
from a relatively limited adaptation corpus, making
the allocation of embedding capacity important.
We compare our TF-IDF-based selection against
frequency-based selection, random selection, and
Engram-inspired hash routing on Bio8K.

As shown in \Cref{tab:selection-current}, TF-IDF achieves
72.25\% accuracy, compared with 51.71\%
for hashing and 24.43\% for frequency-based selection.
Despite covering only 27.95\% of training-token positions,
TF-IDF substantially outperforms methods with approximately
94\% coverage.
For 98.67\% of individuals, TF-IDF selects at least one
lexical entry unique to their name, compared with 59.02\%
for frequency-based selection.
These results highlight the importance of selecting
informative lexical patterns rather than maximizing
token coverage.

\paragraph{Contribution of lexical embeddings.}
We next examine which lexical embeddings the trained
model relies on for factual acquisition.
Masking lexical embeddings at inference
reduces WikiDYK acquisition from 33.63\% (\Cref{tab:practical}) to 3.17\%
and Bio32K accuracy from 85.78\% to 0.47\%
(\Cref{tab:masking-current}).

The contribution also depends strongly on $n$-gram order.
Retaining only unigram embeddings yields 5.85\% on
WikiDYK and 1.04\% on Bio32K, whereas retaining
bigram and trigram embeddings preserves 28.01\%
and 79.86\%, respectively.
Together, these findings highlight the importance
of learning informative, higher-order lexical patterns
for post-training adaptation.

\input{tables/masking-current}

\subsection{Memory Localization}
\label{sec:analysis-placement}

We investigate where lexical embeddings contribute most
within the frozen backbone by masking
layer groups and projection types.

As shown in \Cref{tab:masking-current}, masking early-layer
lexical embeddings has little effect on factual acquisition,
whereas masking late-layer embeddings causes substantial
performance degradation on both benchmarks.
This contrasts with pre-training architectures such as
Engram~\citep{engram}, which favor early lexical memory
insertion to facilitate local pattern reconstruction.
Our findings suggest that lexical memory may play a
different role during post-training, where learned
embeddings help connect new factual knowledge to
the frozen backbone's existing representations.

We further find that lexical embeddings contribute
through both attention and feed-forward projections.
Masking either group reduces factual acquisition
performance on WikiDYK and Bio32K, with a larger
effect from attention masking.
These results suggest that lexical adaptation is
integrated across multiple transformation types,
rather than relying on a single component.

\input{section/variation}

\subsection{Lexical Steering}
\label{sec:analysis-steering}
\input{figures/bio-steering}
Finally, we investigate whether learned lexical embeddings
can directly steer the model's factual predictions.
Inspired by embedding interventions in STEM~\citep{stem},
we replace the lexical embeddings associated with one
person's name with those of another person, while
keeping the input tokens and model weights unchanged.

As illustrated in \Cref{fig:bio-steering}, this intervention
redirects the model's answers toward the donor person's
facts, even though the question still refers to the
original person.
We modify only lexical matches contained entirely within
the person's name, leaving other matches unchanged.

\begingroup
\widowpenalties 3 10000 10000 0
Across 24 selected entity pairs, the resulting answers
match the donor's facts in all 24 primary-attribute
interventions.
Using the same embedding replacements for a second
attribute produces donor-consistent answers in 22 cases.
These~\mbox{results} demonstrate that learned lexical embeddings
provide a direct means of steering entity-specific
factual predictions.\par
\endgroup

%% file: tables/selection-current.tex
\begin{table}[!htbp]
\centering\footnotesize
\setlength{\tabcolsep}{5pt}
\begin{tabular}{lccc}
\toprule
Bank & Acc. & \makecell{Token\\coverage} & \makecell{Entity-specific\\coverage} \\
\midrule
TF-IDF & 72.25 & 27.95 & 98.67 \\
Frequency & 24.43 & 94.03 & 59.02 \\
Random & \phantom{0}4.53 & \phantom{0}9.37 & 22.78 \\
Hash & 51.71 & 94.11 & 48.23 \\
\bottomrule
\end{tabular}
\caption{\textbf{Effect of lexical pattern selection.}
Accuracy (\%) on Bio8K with
32K bank entries.
Token coverage denotes the percentage of training-token
positions with at least one matching lexical key.
Entity-specific coverage is the percentage of individuals with a lexical key unique to their name.
Hashing uses an Engram-inspired addressing scheme
within \mname.}
\label{tab:selection-current}
\end{table}

%% file: tables/masking-current.tex
\begin{table}[t]
\centering\footnotesize
\scalebox{0.95}{\begin{tabular}{lcc}
\toprule
Inference condition & WikiDYK $\uparrow$ & Biography $\uparrow$ \\
\midrule
\textbf{\mname} & \textbf{33.63} & \textbf{85.78} \\
\midrule
\rowcolor{SubHeaderRow}
\multicolumn{3}{c}{\textit{Lexical components}} \\
\midrule
Mask all lexical embeddings & \phantom{0}3.17 & \phantom{0}0.47 \\
Keep unigrams only & \phantom{0}5.85 & \phantom{0}1.04 \\
Mask unigrams & 28.01 & 79.86 \\
\midrule
\rowcolor{SubHeaderRow}
\multicolumn{3}{c}{\textit{Layer groups}} \\
\midrule
Mask early layers & 32.92 & 83.65 \\
Mask middle layers & 31.77 & 44.53 \\
Mask late layers & \phantom{0}4.97 & 16.97 \\
\midrule
\rowcolor{SubHeaderRow}
\multicolumn{3}{c}{\textit{Projection types}} \\
\midrule
Mask attention projections & 10.89 & \phantom{0}6.93 \\
Mask MLP projections & 18.04 & 60.62 \\
\bottomrule
\end{tabular}
}
\caption{\textbf{Contribution of lexical memory across components and layers.}
WikiDYK acquisition and Bio32K accuracies~(\%) after selectively masking lexical embeddings at
inference time.
All interventions use trained \mname checkpoints
without retraining.
}
\label{tab:masking-current}
\end{table}

%% file: section/variation.tex
\subsection{Robustness to Lexical Variations}
\label{sec:variation}
We test the robustness of \mname's lexical
addressing with four variants of factual QA prompts. On Bio32K, we vary capitalization to
change subword segmentation or replace one character in
a name to introduce a typo. We also name a person first and use a pronoun in the question.
On WikiDYK, we replace names with aliases from Wikipedia
articles and training texts.

\begin{table}[!ht]
\centering\footnotesize
\setlength{\tabcolsep}{3pt}
\begin{tabular}{lcccc}
\toprule
Method & Re-token. & Typo & Pronoun & Alias \\
\midrule
LoRA & 2.75 & \phantom{0}3.27 & \phantom{0}6.61 & 27.76 \\
BoRA & 2.17 & \phantom{0}2.88 & 21.52 & 26.96 \\
SMoRA & 2.12 & \phantom{0}3.35 & \phantom{0}6.49 & 27.33 \\
LoRA-MoE & 2.41 & \phantom{0}3.53 & \phantom{0}7.97 & 28.83 \\
\rowcolor{LexARow}
\textbf{\mname} & \textbf{8.67} & \textbf{22.46} & \textbf{84.85} & \textbf{36.12} \\
\bottomrule
\end{tabular}
\caption{\textbf{Robustness to lexical variations.}
We report test accuracy (\%) on Bio32K for re-tokenization,
typos, and pronouns, and on WikiDYK for aliases.}
\label{tab:variation}
\end{table}

As shown in \Cref{tab:variation}, \mname achieves the highest
accuracy in all four settings. For pronouns, \mname scores 84.85\% vs.\ 21.52\% for BoRA.
Masking lexical matches in the preceding name reduces accuracy
to 0.52\%, confirming the role of the earlier mention.
On WikiDYK, \mname also outperforms the strongest baseline
by 7.29\,pp when entity names are replaced with aliases.

%% file: figures/bio-steering.tex
\begin{figure}[!t]
\centering
\includegraphics[width=\columnwidth]{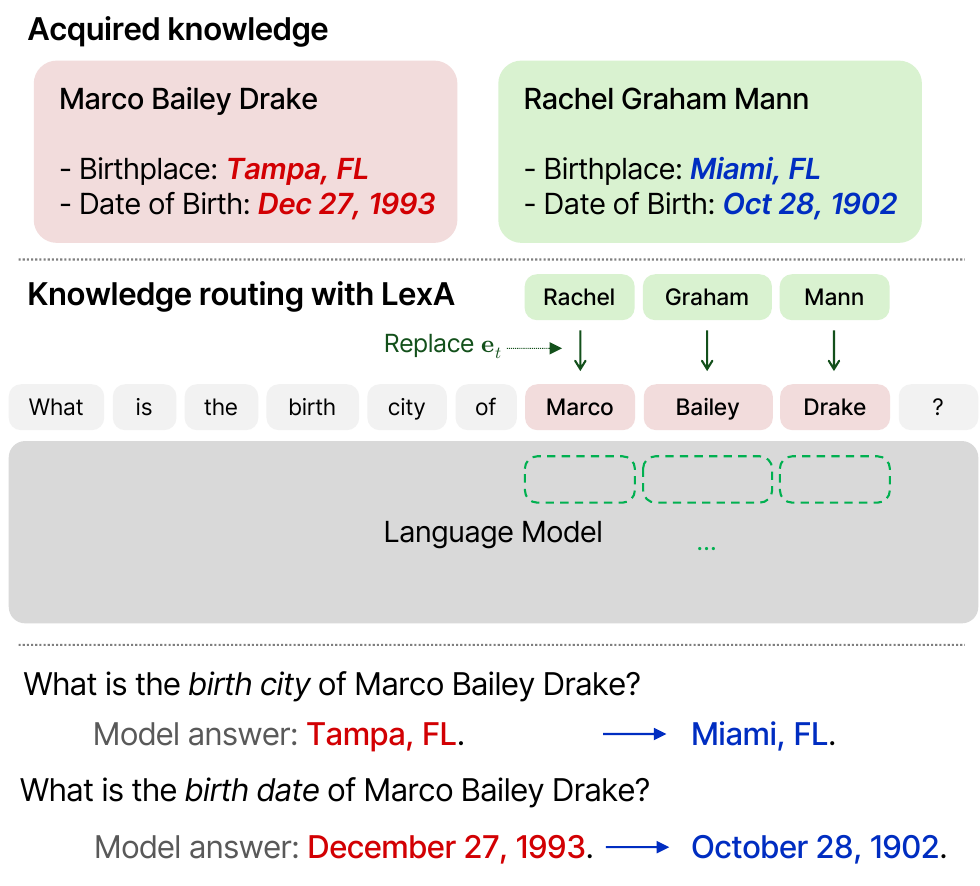}
\caption{\textbf{Lexical steering through name-route swaps.} Name-internal routes for person A access person B\textquotesingle s learned entries while input tokens, model weights, and boundary-crossing routes remain fixed. The same donor bundle is used for both attribute questions. This selected QA-supervised example uses a 128K-entry bank.}
\label{fig:bio-steering}
\end{figure}

%% file: section/conclusion.tex
\section{Conclusion}
\label{sec:conclusion}
We introduced \mname, a CPU-backed adaptation
architecture that scales trainable capacity beyond
GPU memory through a lexical embedding bank
and a compact GPU-resident gated module.
Predictable access and sparse optimization
enable training while keeping the bank
in CPU memory.
Experiments demonstrate improved knowledge acquisition
as lexical capacity grows, with nearly constant
training throughput and modest GPU memory overhead.
On downstream tasks, \mname achieves comparable or better
performance than existing PEFT methods.
These results highlight CPU memory as a
source of scalable post-training capacity.

%% file: section/limitations.tex
\section*{Limitations}
Our study focuses on establishing CPU-backed lexical adaptation as a practical approach to scaling post-training capacity. While our experiments demonstrate its effectiveness across knowledge acquisition and supervised fine-tuning, exploring substantially larger language models and large-scale training setup remains an important direction for future work. Further opportunities include adapting lexical routing to more diverse training settings and investigating how large external parameter stores can support continual adaptation over time.

LexA scales adaptation capacity by expanding the lexical bank while accessing only a few entries per token. As with other input-dependent sparse adapters, the routing step cannot be folded into fixed backbone weights. With all adapters unmerged, LexA achieves throughput comparable to LoRA while substantially outperforming the evaluated sparse-routed baselines in inference speed.

\section*{Ethical Considerations}
By expanding trainable adaptation capacity, \mname may
increase the memorization of sensitive, proprietary, or
incorrect information.
Lexical routing does not inherently provide privacy
protection or guarantee selective forgetting.
Responsible deployment therefore requires appropriate
data provenance, access controls, and evaluation of
unwanted memorization.
Such evaluations should test whether the model reveals
sensitive facts when a question is rephrased or a person
is referred to by an alias.
Our experiments use synthetic biographies and existing
datasets, and do not establish guarantees of factual
correctness, privacy, or safe downstream behavior.

%% file: section/appendix.tex
\section{Implementation Details}
\label{app:implementation}

\subsection{Adapter Implementation}
\label{app:adapter-impl}

\paragraph{Placement and initialization.}
We apply \mname to seven projections in each transformer
block: the query, key, value, and output projections
in attention, and the gate, up, and down projections
in the feed-forward network.
Each projection maintains its own trainable
$\mathbf{G}$, $\mathbf{P}$, $\mathbf{s}$, and $\mathbf{E}$,
while sharing the same lexical key inventory.
Original projection biases, when present, are preserved.
Unless otherwise specified, we use rank $r=16$,
SiLU activation, and no adapter dropout.
We initialize $\mathbf{G}$ with Kaiming-uniform,
$\mathbf{P}$ and $\mathbf{E}$ with zeros, and
$\mathbf{s}$ with ones.
A fixed residual multiplier $\gamma$ (default $2.0$)
is absorbed into the effective $\mathbf{P}$ in \Cref{eq:rama}.

\paragraph{Lexical bank construction.}
\label{app:bank-details}
We apply lowercase and whitespace normalization
consistently during bank mining and lookup,
without modifying model inputs or targets.
Candidate $n$-grams are extracted from training data
without crossing record or excluded-token boundaries.
Identical records are deduplicated for selection statistics,
and score ties are broken lexicographically by token-ID tuples.
The top $M$ candidates ranked by \Cref{eq:bank-score}
form the lexical key inventory.

\subsection{CPU-Resident Training}
\label{app:cpu-training}

\paragraph{Deferred AdamW.}
We maintain per-row optimizer clocks to defer updates
for inactive lexical rows.
Upon access, missed zero-gradient AdamW steps are
accounted for, including moment decay and bias correction,
before applying the current gradient.
This preserves the dense AdamW recurrence in exact arithmetic.

We store each row's weights $w$, moments $m,v$,
and last applied step $c$. Before each read,
Algorithm~\ref{alg:deferred} replays updates through step $T$
using the recorded learning rates $\eta_t$ and weight decays $\lambda_t$.

\begin{algorithm}[H]
\caption{Replay of missed AdamW updates}
\label{alg:deferred}
\small
\begin{algorithmic}[1]
\Procedure{Replay}{$w,m,v,c,T$}
  \For{$t=c+1,\ldots,T$}
    \State $m\gets\beta_1 m,\quad v\gets\beta_2 v$
    \State $\hat m\gets m/(1-\beta_1^t)$
    \State $\hat v\gets v/(1-\beta_2^t)$
    \State $w\gets(1-\eta_t\lambda_t)w$
    \State $w\gets w-\eta_t\hat m/(\sqrt{\hat v}+\epsilon)$
  \EndFor
  \State $c\gets T$
  \State \Return $(w,m,v,c)$
\EndProcedure
\end{algorithmic}
\end{algorithm}

We apply the current gradient at step $T+1$ and set $c=T+1$.
We replay updates for rows read at evaluation
and all rows before checkpointing.

\paragraph{Replay cost.}
Replaying $k$ missed steps requires $O(k)$ arithmetic per
parameter. We read parameters and moments once and write
them back after replay.
On an RTX 3090, replaying 1, 16, 64, 256 and 1,024 steps
for 11,204 rows of width 3,136 takes 1.29, 1.31, 3.48,
13.1 and 51.1\,ms, respectively.

\subsection{Baseline Implementations}
\label{app:baselines}
\paragraph{LoRA variants.}
LoRA-MoE follows the expert-routing configuration
of SMoRA, using independent low-rank experts,
a bias-free linear router, and top-two softmax
weights renormalized over the selected experts.
Baseline-specific scaling and auxiliary objectives
are retained.

\paragraph{Engram Adapter.}
Following \citet{embeddingadapter}, we insert the adapter
at layers 1, 3, 7, and 15 and use four hashes for each of
three $n$-gram groups. To match the active parameter count
of \mname, we choose the smallest per-hash width $d_h$
divisible by 16 that reaches this budget. We then choose
the smallest prime bucket count $M_h$ for which the
12 tables store at least as many parameters as the
lexical bank of \mname. The resulting $(d_h,M_h)$ pairs
are $(208,164683)$ on Bio32K, $(256,267611)$ on WikiDYK,
and $(192,178417)$ on the seven downstream benchmarks.

\paragraph{MEFT.}
Following the implementation of \citet{meft}, we retain
the top 64 keys per token. With rank $r$ and $E$ experts,
probing $n$ experts scores $nr/E$ keys per token. We therefore
select $(r,E,n)$ jointly to match both the active and total
parameter counts of \mname within 1\%. Among feasible
configurations, we favor $E$ closest to $\sqrt{r}$.
We use $(7345,65,2)$ on Bio32K, $(9744,116,3)$ on WikiDYK,
and $(3720,62,3)$ on the downstream benchmarks.
For efficiency measurements, we perform routing and
top-$k$ selection on the CPU.

\section{Experimental Setup}
\label{app:setup}

\paragraph{Optimization.}
Unless otherwise specified, we use AdamW with
$(\beta_1,\beta_2)=(0.9,0.999)$,
$\epsilon=10^{-8}$, zero weight decay,
and gradient clipping at $1.0$.
The default learning rates are $3\times10^{-4}$
for dense, shared, and router parameters and
$3\times10^{-3}$ for lexical embeddings.
We use a constant learning rate without warmup.

\subsection{Synthetic Biographies}
\label{app:scale}
For synthetic biographies, we use the inventory from
\texttt{composition-bound}, with five biography permutations
and six attributes per individual.
The population sizes are 8,192, 16,384, and 33,332.
Training uses global batch size 512 and maximum sequence
length 256, with greedy generation evaluated by normalized
exact match.
Confidence intervals are obtained by bootstrapping
individuals and are conditional on a single checkpoint.

\paragraph{Lexical variations.}
\label{app:variations}
We use the 128K bank on Bio32K and keep the target
fact fixed across prompts. For re-tokenization, we change
the capitalization of each name to induce a different
subword segmentation. For typos, we replace a single
character in the name. For pronouns, we introduce
the name before the question and replace the name in the
question with a pronoun.

\subsection{WikiDYK}
\label{app:augment}
For WikiDYK, we use Qwen2.5-1.5B Base and train for
ten epochs with global batch size 64 and maximum
sequence length 256.
Evaluation extracts the span following the last
\texttt{\#\#\# Final Answer:} marker and applies
case-sensitive substring matching.

\paragraph{Training data construction.}
We prompt Qwen3-30B-A3B-Instruct-2507 with temperature 0.7, top-$p$ 0.9 and top-$k$ 20. For each fact we request four rewrites preserving entities, dates and numbers without adding outside information. For each training QA pair we provide the fact, question and answer and request a one-sentence explanation grounded in the fact. We reject duplicates, malformed responses and numerical inconsistencies, allowing two retries. The generator receives only facts and QA pairs from the training split.

Across 12,290 facts we retain 49,090 rewrites. Of 51,243 training QA pairs, 49,090 receive an explanation before the original answer. All methods use the same 3.45M supervised tokens per epoch.

\paragraph{Aliases.}
We use the 256K bank and construct 3,264 variants of
2,806 questions across 2,390 facts by replacing entity
names with aliases extracted from Wikipedia articles
and training texts.

\subsection{General-Purpose Adaptation}
\label{app:tasks}
We fine-tune Qwen3-1.7B-Base with a global batch size of 64
and a single seed. We use $r=16$ and $M=128$K for \mname.
For each dataset, we apply the same training schedule to all
methods and evaluate the final checkpoint.
\Cref{tab:task-setup} summarizes the training configurations.

For each method, we compute a 95\% confidence interval for the
seven-benchmark average using a normal approximation with a
bootstrap standard error. We resample examples within each
benchmark, using the same sentence indices for both translation
directions. We recompute micro-F1 and corpus chrF++ on 20,000
bootstrap samples and use the exact bootstrap variance for
binary scores. The 95\% confidence intervals for the average
scores have half-widths ranging from 1.36 to 1.38 points
across methods.

\begin{table}[!htbp]
\centering\footnotesize
\setlength{\tabcolsep}{3.5pt}
\begin{tabular}{lcccc}
\toprule
Training set & Examples & Epochs & Steps & Length \\
\midrule
Few-NERD & 131K & 2 & 4,110 & 512 \\
TriviaQA & 87K & 3 & 4,098 & 256 \\
MNLI & 392K & 1 & 6,132 & 512 \\
DGT (Mt$\to$En) & 131K & 2 & 4,088 & 512 \\
DGT (Ga$\to$En) & 131K & 2 & 4,088 & 512 \\
OpenCodeInstruct & 26.8K & 3 & 1,257 & 1,024 \\
\bottomrule
\end{tabular}
\caption{\textbf{Training configurations for general-purpose adaptation.}
Length is the maximum sequence length.}
\label{tab:task-setup}
\end{table}

\paragraph{Language understanding.}
For Few-NERD \citep{crfewnerd}, we train on the supervised split and evaluate 2,000 test sentences, requiring a match on both span and fine-grained type. For closed-book TriviaQA~\citep{crtriviaqa}, we score 2,000 validation questions against the accepted aliases. For MNLI~\citep{crmnli}, we measure label accuracy on 2,000 examples from the matched validation split.

\paragraph{Translation.}
We train on Maltese--English and Irish--English pairs from DGT-TM (OPUS, 2021). We translate into English and compute chrF++ on the FLORES-200 devtest split~\citep{crflores}, with 1,012 sentences per language.

\paragraph{Code generation.}
We fine-tune on 26,805 Python examples from NVIDIA OpenCodeInstruct and evaluate with EvalPlus v0.3.1~\citep{crevalplus}. \Cref{tab:tasks} reports pass@1 on the expanded tests.

\subsection{Training Efficiency}
\label{app:memory}
The evaluated configurations are LoRA $r=16$,
BoRA $r=16,b=16$, SMoRA $R=16,k=9$,
LoRA-MoE $r=8,E=4,k=2$, and \mname $r=16$.

Each job uses 16 CPU cores, 160\,GB host RAM,
and four OpenMP threads.
After five warmup updates, throughput is measured
as the median of three ten-update intervals.
We report supervised tokens per second and
peak allocated GPU memory.

For \Cref{tab:memory}, we run the methods concurrently
on separate RTX 3090 GPUs on one host with activation
checkpointing. We use $M=256$K for \mname and report
median throughput over three rounds.

\input{section/additional}

%% file: section/additional.tex
\section{Additional Results}
\label{app:results}

\subsection{Inference Efficiency}
\label{app:inference-efficiency}

We use greedy decoding without EOS stopping.
After one warmup, each round measures 128-token generation
three times at batch size 32. Throughput is computed as
$32\times128/t_{128}$ using the median timing, including prefill.
Results average two rounds per job.
All runs use unmerged adapters without CUDA graphs.
At batch size one, we measure decoding throughput separately.

\input{tables/serving-scaling}
\Cref{tab:serving-scaling} demonstrates that \mname
maintains efficient inference as the lexical bank scales.
Increasing the CPU-resident bank size by 16$\times$ raises
peak GPU memory by only 0.31\,GiB without a systematic
decline in throughput.
With the bank on GPU, \mname achieves throughput comparable
to unmerged LoRA (0.800K vs.\ 0.819K tokens/s).
At $M=256\mathrm{K}$, CPU placement reduces peak
GPU memory by 2.71\,GiB compared to GPU placement,
with only 2.8\% lower throughput.

\paragraph{Batch size and latency.}
At batch size one on the H100, LoRA generates 32.2 tokens/s
and \mname generates 31.8 with a GPU bank and 30.3 with a CPU bank.
On an RTX 3090, offloading increases decoding latency from
52.68 to 53.82\,ms per step. Embedding lookup and transfer
account for 41.5\% of the increase and per-projection setup
for 48.4\%.

\subsection{Scaling to 1M Entries}
\label{app:million}
We train for ten epochs (5,210 updates on Bio32K and
15,630 on Bio100K) and evaluate on 99,996 and 300,000
questions, respectively. On Bio100K, we keep the same
10.10M-parameter GPU module and store the 128K bank
on the CPU and the 1M bank on the GPU.

\begin{table}[!ht]
\centering\footnotesize
\setlength{\tabcolsep}{4pt}
\begin{tabular}{lcccc}
\toprule
Dataset & LoRA & \mname (128K) & \mname (1M) & $\Delta$ (pp) \\
\midrule
Bio32K & 12.2 & 87.2 & 70.3 & $-16.9$ \\
Bio100K & \phantom{0}5.2 & 54.4 & 88.8 & $+34.4$ \\
\bottomrule
\end{tabular}
\caption{\textbf{QA accuracy (\%) on B300 GPUs.}
Both methods use $r=16$. We average LoRA over three
seeds on Bio32K. $\Delta$ is the change from 128K to 1M.}
\label{tab:million}
\end{table}
\input{tables/general}
Scaling to 1M entries improves accuracy on Bio100K, which contains 100,000 individuals.
On Bio32K, 38\% of the 1M entries occur at most four
times in training.

\subsection{Multi-Domain Supervised Fine-Tuning}
\label{app:mixture}
We train on a balanced mixture of math, commonsense reasoning,
and code instruction data from Math14K~\citep{hu-etal-2023-llm}, Commonsense170K~\citep{hu-etal-2023-llm},
and CodeAlpaca20K~\citep{codealpaca20k}, respectively.
Models are trained for one pass over the instruction
mixture.
All benchmarks use generative evaluation rather
than likelihood-based multiple-choice scoring.
HumanEval is evaluated using functional pass@1.
The reported average weights the six benchmarks equally.
We evaluate a single checkpoint per method on six benchmarks
covering math, commonsense reasoning, and code generation. We use
GSM8K~\citep{gsm8k}, PIQA~\citep{piqa}, HellaSwag~\citep{hellaswag}, WinoGrande~\citep{winogrande},
ARC-Challenge~\citep{arcc}, and HumanEval~\citep{humaneval}.

On multi-domain supervised fine-tuning, \mname achieves
comparable or better performance. As shown in \Cref{tab:general},
\mname averages 83.78\%, compared with 82.86 to 83.40\% across
baselines.

\subsection{Generalization to Paraphrases}
\label{app:paraphrase}
To assess whether lexical overlap with the generated
rewrites and explanations accounts for the gains on
WikiDYK, we filter the paraphrase test set. We exclude
a question if it contains any word that appears in the
generated text but is absent from the original fact and
its training QA pairs. We ignore stopwords using the
NLTK English stopword list.

\begin{table}[!ht]
\centering\footnotesize
\setlength{\tabcolsep}{5pt}
\begin{tabular}{lcccc}
\toprule
& \multicolumn{2}{c}{Lower budget} & \multicolumn{2}{c}{Higher budget} \\
\cmidrule(lr){2-3}\cmidrule(lr){4-5}
Method & Full & Filtered & Full & Filtered \\
\midrule
LoRA & 25.92 & 26.01 & 33.28 & 33.92 \\
BoRA & 28.09 & 29.01 & 33.60 & 34.43 \\
SMoRA & 25.37 & 25.34 & 31.77 & 31.91 \\
LoRA-MoE & 28.19 & 28.21 & 34.60 & 34.94 \\
\rowcolor{LexARow}
\textbf{\mname} & \textbf{34.91} & \textbf{36.85} & \textbf{38.81} & \textbf{40.61} \\
\bottomrule
\end{tabular}
\caption{\textbf{Paraphrase accuracy (\%) on WikiDYK.}
We evaluate the checkpoints from \Cref{tab:practical} on the
12,290 questions and the 3,137 retained after filtering.}
\label{tab:paraphrase}
\end{table}

As shown in \Cref{tab:paraphrase}, \mname outperforms the
strongest baseline on the filtered set by 7.84\,pp at the
lower budget and 5.67\,pp at the higher budget.

\subsection{Correctness of Deferred AdamW}
\label{app:replay}

\begin{table}[!ht]
\centering\footnotesize
\setlength{\tabcolsep}{5pt}
\begin{tabular}{lccc}
\toprule
AdamW (FP32) & Weights & 1st moment & 2nd moment \\
\midrule
Dense & 6.96 & 4.96 & 16.5 \\
Deferred & 6.92 & 4.81 & 16.4 \\
\bottomrule
\end{tabular}
\caption{\textbf{Numerical accuracy of deferred AdamW.}
We report the largest relative $\ell_2$ error ($\times 10^{-7}$)
across three configurations for each tensor, using dense
FP64 AdamW as the reference.}
\label{tab:adamw-check}
\end{table}

We compare dense and deferred FP32 AdamW with dense
FP64 AdamW after 240 training steps. We test three
configurations with different initializations and weight
decay settings. Each run uses a warmup followed by cosine
decay and gradient clipping, and resumes from a checkpoint
at step 150. The deferred optimizer replays 909K row updates
per run. In \Cref{tab:adamw-check}, both
FP32 implementations yield comparable numerical errors.

%% file: tables/serving-scaling.tex
\begin{table}[!htbp]
\centering\footnotesize\setlength{\tabcolsep}{2.2pt}
\begin{tabular}{lccc}
\toprule
Method & \makecell{Bank\\$M$} & \makecell{Generation\\Ktok/s $\uparrow$} & \makecell{GPU Peak\\GiB $\downarrow$} \\
\midrule
\rowcolor{SubHeaderRow}
\multicolumn{4}{c}{\textit{Baselines}} \\
\midrule
LoRA & -- & 0.819 & 12.45 \\
BoRA & -- & 0.662 & 12.45 \\
SMoRA & -- & 0.505 & 12.50 \\
LoRA-MoE & -- & 0.208 & 27.41 \\
\midrule
\rowcolor{SubHeaderRow}
\multicolumn{4}{c}{\textit{\mname w/ CPU bank}} \\
\midrule
\mname & 16K & 0.769 & 12.13 \\
\mname & 32K & 0.765 & 12.19 \\
\mname & 64K & 0.758 & 12.29 \\
\mname & 128K & 0.746 & 12.38 \\
\mname & 256K & 0.778 & 12.44 \\
\midrule
\rowcolor{SubHeaderRow}
\multicolumn{4}{c}{\textit{\mname w/ GPU bank}} \\
\midrule
\mname & 256K & 0.800 & 15.15 \\
\bottomrule
\end{tabular}
\caption{\textbf{End-to-end generation throughput and peak GPU memory.}
Measurements use Qwen2.5-1.5B on an H100 80GB GPU
with batch size 32, 2K-token prompts, and 128 generated tokens.
Throughput is generated tokens divided by the full generation time, including prefill;
peak GPU allocation includes the backbone, adapters, KV cache, and activations.}
\label{tab:serving-scaling}
\end{table}

%% file: tables/general.tex
\begin{table*}[!t]
\centering\footnotesize\setlength{\tabcolsep}{1.5pt}
\begin{adjustbox}{max width=\textwidth}
\begin{tabular}{lccccccccc}
\toprule
Method & \makecell{Active\\Params (M) $\downarrow$} & \makecell{GPU\\Params (M) $\downarrow$} & GSM8K $\uparrow$ & PIQA $\uparrow$ & HellaSwag $\uparrow$ & WinoGrande $\uparrow$ & \makecell{ARC-\\Challenge $\uparrow$} & \makecell{HumanEval\\pass@1 $\uparrow$} & Avg. $\uparrow$ \\
\midrule
LoRA & 40.38 & 40.38 & 82.56 & 89.01 & 93.05 & 77.98 & 89.25 & 67.68 & 83.26 \scalebox{0.6}{$\pm 1.35$} \\
BoRA & 41.19 & 41.19 & 80.59 & 87.98 & 93.31 & 79.32 & 88.91 & 67.07 & 82.86 \scalebox{0.6}{$\pm 1.36$} \\
SMoRA & 40.84 & 58.51 & 83.70 & 88.41 & 93.06 & 78.14 & 88.82 & 68.29 & 83.40 \scalebox{0.6}{$\pm 1.35$} \\
LoRA-MoE & 44.91 & 85.28 & 81.80 & 89.12 & 93.25 & 78.22 & 88.65 & 68.90 & 83.32 \scalebox{0.6}{$\pm 1.35$} \\
\mname ($M=256\mathrm{K}$) & 40.40 & 40.39 & 84.61 & 88.63 & 93.11 & 79.40 & 88.65 & 68.29 & 83.78 \scalebox{0.6}{$\pm 1.34$} \\
\bottomrule
\end{tabular}
\end{adjustbox}
\caption{\textbf{General-purpose adaptation on six benchmarks.} We report benchmark scores using the Qwen2.5-7B-Base backbone. Avg. is the equally weighted mean of all six scores, computed before rounding, with normal-approximation 95\% CIs from benchmark-stratified question bootstrap standard errors. Active counts include routers and accessed lexical vectors, while GPU counts exclude \mname\textquotesingle s CPU bank and transient fetched rows. Both counts include trained special-token rows.}
\label{tab:general}
\end{table*}